\documentclass[letterpaper]{article} 
\usepackage{aaai2027}  
\usepackage[hyphens]{url}  
\usepackage{graphicx} 
\usepackage{natbib}  
\usepackage{caption} 
\usepackage{algorithm}
\usepackage{algorithmic}

\usepackage{newfloat}
\usepackage{listings}
\DeclareCaptionStyle{ruled}{labelfont=normalfont,labelsep=colon,strut=off} 
\floatstyle{ruled}
\newfloat{listing}{tb}{lst}{}
\floatname{listing}{Listing}

\usepackage{booktabs}
\usepackage{amsmath,amssymb}

\title{FWC-WAM: Learning Action-Relevant Perception from Future World Changes}
\author{
    Xin Jin\textsuperscript{\rm 1}\equalcontrib,
    Haisheng Su\textsuperscript{\rm 2}\equalcontrib\thanks{Project lead.},
    Xin Zhang\textsuperscript{\rm 2},
    Jingcheng Zhang\textsuperscript{\rm 1},\\
    Zhenjie Yang\textsuperscript{\rm 4},
    Wei Wu\textsuperscript{\rm {2,3}}, 
    Fei Hui\textsuperscript{\rm 1}\corresponding\\
}
\affiliations{
    \textsuperscript{\rm 1}Chang'an University \quad
    \textsuperscript{\rm 2}Manifold AI \quad
    \textsuperscript{\rm 3}Tsinghua University \quad
    \textsuperscript{\rm 4}The University of Hong Kong

    \{jinxin,feihui\}@chd.edu.cn
}

\nocopyright

\begin{document}

\maketitle

\begin{abstract}
World Action models jointly learn future dynamics and robot manipulation.
However, common coupling strategies---shared features, joint prediction, or
conditioning actions on generated futures---do not ensure that the policy
grounds its decisions in action-relevant regions of the current observation.
Consequently, a model may predict plausible futures while its policy exploits
spurious visual cues; conditioning on generated futures also introduces an
uncertain and costly deployment-time intermediate. We propose FWC-WAM, which
uses future world changes to supervise current action perception during
training without altering the inference graph. Future-Change Perceptual
Alignment (FPA) converts these changes into camera-aware soft spatial targets
and aligns them with the policy's native action-to-observation attention.
Unsupported Attention Debiasing (UAD) complements this positive supervision by
mining high-attention regions weakly supported by future changes as hard
negatives and suppressing them. Both targets are derived directly from the
model's native video latents, require neither manual spatial annotations nor
an external perception model, and are discarded after training. Across two
simulation suites and real-robot experiments, FWC-WAM consistently achieves
leading performance. On LIBERO-Plus, it yields a 53.6\% relative improvement
over the FastWAM baseline. These results indicate that future prediction can better
support action learning by teaching the policy what to perceive, rather than serving as an additional policy input.
\end{abstract}


\section{Introduction}
\label{sec:introduction}

A robot must infer not only what is visible now, but which parts of the current
scene will matter as an action unfolds. World Action models (WAMs) appear
well suited to this problem because they learn future visual dynamics and
robot actions in a shared architecture~\cite{lingbot-va,yu2025mowm,ye2026gigaworld}.
Their video objective exposes the model to motion, interaction, and state
change that ordinary behavior cloning does not explicitly capture, leading to
promising results in language-conditioned and long-horizon
manipulation~\cite{su2026worldscapepolicy2,black2025pi05,lin2026holobrain}.

\begin{figure}[t]
    \centering
    \includegraphics[width=\columnwidth]{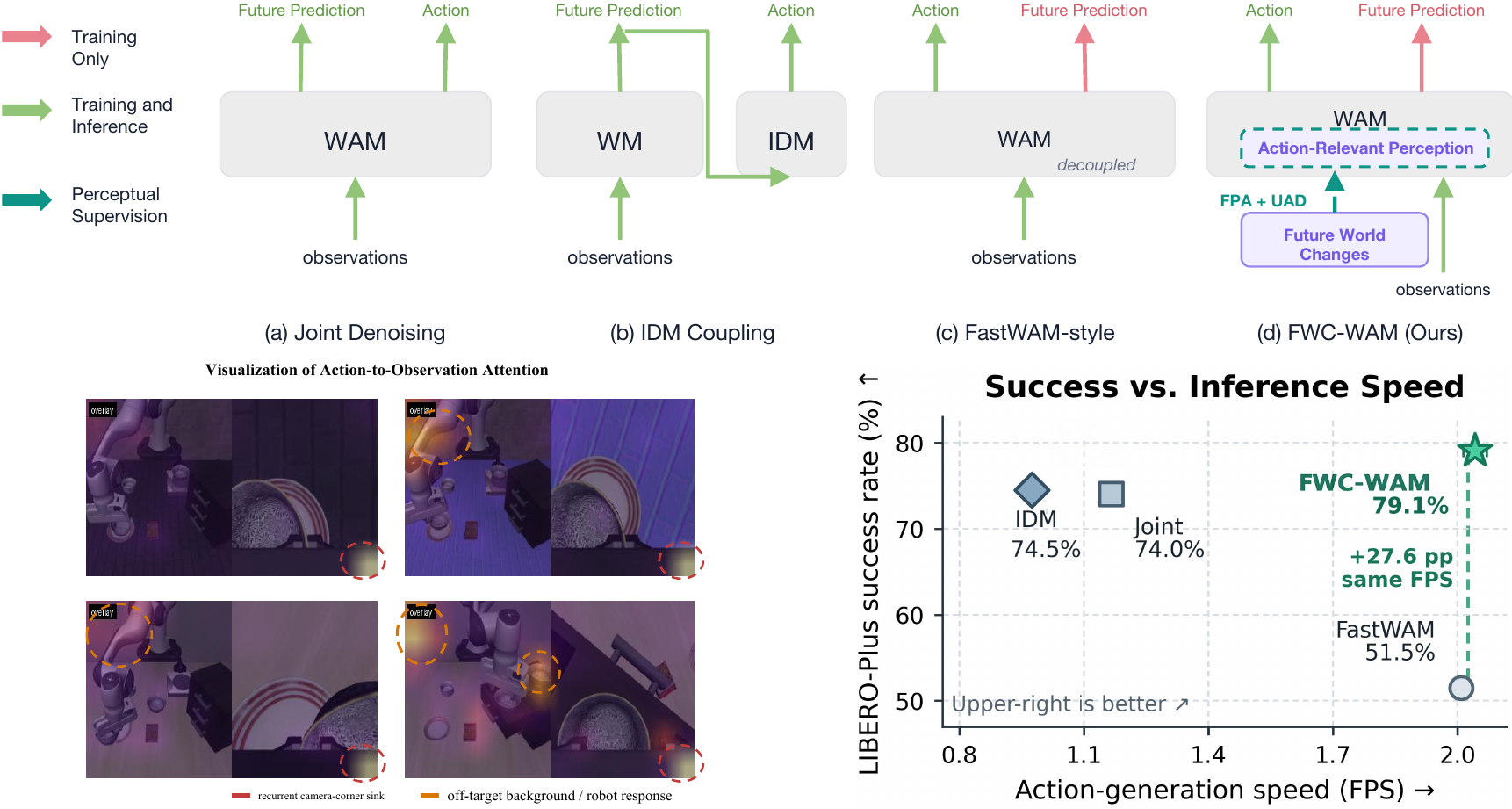}
    \caption{Top: four World Action
    interfaces; our method uses future changes only as training-time
    perceptual supervision. Bottom: decoupled attention forms camera-corner
    and off-target sinks, whereas \textsc{FWC-WAM} improves LIBERO-Plus
    success without reducing speed.}
    \label{fig:motivation}
\end{figure}

Yet learning to predict the future and using that knowledge for control are
not the same. Existing WAMs connect world and action learning by sharing
representations~\cite{yuan2026fastwam,ye2026gigaworld}, jointly predicting video~\cite{dreamzero} and actions, or conditioning actions
on generated futures~\cite{lingbot-va}. Figure~\ref{fig:motivation} contrasts these interfaces:
joint denoising couples peer prediction streams, IDM consumes a predicted
future during action inference, and FastWAM-style learning removes that
dependency but leaves the world and action objectives perceptually decoupled.
These mechanisms specify \textbf{\emph{how} information can flow between branches, but
not \emph{what} the action branch should learn from future dynamics}. The video
branch may therefore predict plausible scene evolution while the action branch
continues to minimize imitation loss using static backgrounds, image
boundaries, or other incidental correlations, yielding a competent world
predictor but brittle current-observation grounding.

Conditioning the policy on a generated future makes the connection explicit,
but does not close this supervision gap. It turns the future into an uncertain
intermediate whose errors can propagate into the action, adds generation and
processing cost at deployment, and still does not directly teach the policy
which current visual evidence supports the demonstrated action. This leads to
our central question:
\textit{Can future world changes improve action learning without becoming an
additional policy input?}

Our key insight is to treat the demonstrated future as a \emph{teacher}, not
an input. Once a demonstration reveals how the world evolves, the resulting
change pattern provides privileged hindsight about where the consequences of
the action appear. During training, this signal can supervise how action
queries read the current observation; at deployment, the policy acts from the
same observations as its backbone. The coupling therefore occurs at the level
of the learning objective: \emph{future world changes supervise current
action-relevant perception}.

We instantiate this idea in \textbf{FWC-WAM} with two complementary
objectives. \textbf{Future-Change Perceptual Alignment (FPA)} converts changes
in demonstration trajectories into a camera-aware soft spatial target and
aligns the model's native action-to-observation attention with it. This target
comes directly from the WAM's video latents and needs neither segmentation
labels nor an external perception model. Positive alignment alone, however,
can leave a few persistent high-attention shortcuts. \textbf{Unsupported
Attention Debiasing (UAD)} therefore mines the strongest attention sinks in
regions weakly supported by future change and suppresses them as hard
negatives. A confidence gate attenuates UAD when the change field is too
diffuse to define reliable negatives. In short, FPA teaches where to look, and
UAD discourages where not to rely.

This supervision is deliberately asymmetric between training and deployment.
The future-derived target, explicit attention recomputation, FPA, UAD, and the
confidence gate are used only during training. Removing them recovers exactly
the backbone's policy inputs, action-generation path, and deployment cost.
FWC-WAM can thus internalize future dynamics without generating or
consuming a future at test time.

Experiments support this story at three levels. First, FWC-WAM reaches
98.6\% on standard LIBERO~\cite{liu2023libero} and 79.1\% on the seven-dimension LIBERO-Plus~\cite{fei25libero-plus}
robustness benchmark, outperforming FastWAM and HiMem-WAM on LIBERO-Plus by 27.6 and 3.1 percentage points, respectively. Second, it
achieves 92.8\% averaged success on clean and randomized RoboTwin~2.0~\cite{chen2025robotwin}. Third,
controlled comparisons and component ablations separate the benefit of
future-change supervision from architectural coupling and show complementary
gains from alignment, debiasing, and confidence gating. We additionally define
a matched physical-robot evaluation to test whether these gains transfer to
long-horizon manipulation without changing inference.

\paragraph{Contributions.}
Our main contributions are summarized as follows:
\begin{itemize}
    \item We identify a supervision gap in World Action models:
    architectural coupling between world and action prediction does not ensure
    that learned dynamics shape current action-relevant perception.

    \item We propose \textbf{FWC-WAM}, which turns demonstrated future
    changes into training-only supervision. \textbf{FPA} aligns current action
    grounding with this hindsight signal, while \textbf{UAD} suppresses
    unsupported shortcuts with confidence-aware hard-negative mining.

    \item We demonstrate strong performance on LIBERO, LIBERO-Plus, and
    RoboTwin~2.0, together with controlled evidence that the gains come from
    better training supervision rather than additional deployment inputs or
    computation.
\end{itemize}

\section{Related Work}
\label{sec:related_work}

\paragraph{Vision--language--action policies.}
Large-scale vision--language--action (VLA) policies have advanced
general-purpose robot control by transferring semantic knowledge from
vision--language pre-training and scaling behavior learning across tasks and
embodiments. RT-1 and RT-2 establish transformer-based robot learning and
web-to-robot knowledge transfer~\cite{rt1,rt2}; OpenVLA and Octo provide
open generalist policies~\cite{openvla,octo}; and generative policies such as
$\pi_0$ produce continuous action chunks through flow
matching~\cite{pi0}. Despite this progress, most VLAs are trained primarily to
map the current observation and instruction to actions, without an explicit
objective for explaining how those actions transform the scene. Consequently,
semantic generalization does not necessarily translate into physical
generalization: recent results report difficulty with unseen motions,
unfamiliar mechanisms, occlusion, and long-horizon subtask
selection~\cite{dreamzero,black2025pi05}. Controlled robustness studies further
show severe sensitivity to modest changes in camera viewpoint, robot initial
state, and background appearance~\cite{fei25libero-plus}. WAMs offer a
complementary route to these limitations. By requiring the model to predict
future world evolution as well as actions, they introduce dense temporal
supervision about motion, interaction, and physical consequences rather than
learning control only from action labels. FWC-WAM builds on this advantage
while targeting how such temporal knowledge shapes the policy's perception of
the current observation.

\paragraph{World models and World Action models.}
World models learn predictive representations of state transitions for
planning and policy learning~\cite{dreamer,dreamerv3}. Recent WAMs bring this
idea into large-scale visuomotor learning by modeling world evolution and
actions in a unified system. GR-1 jointly predicts future images and
actions~\cite{gr1}; WorldVLA, UniVLA, and DreamZero unify video and action
generation through autoregressive or diffusion objectives~\cite{worldvla,univla,dreamzero};
and DiT4DiT couples action denoising to learned video dynamics~\cite{dit4dit}.
Other methods differ in how future information enters control: LingBot-VA uses
a generated future as an action condition~\cite{lingbot-va}, whereas Fast-WAM
shows that video co-training remains useful even when future imagination is
removed at deployment~\cite{yuan2026fastwam}. In parallel, video-based
representation learning demonstrates that future observations provide useful
temporal supervision, but typically distills them into global features or
rewards rather than the query-level grounding of an action
predictor~\cite{r3m,vip,liv}. Most closely related, Bridge-WA derives
future-change targets from a frozen teacher and learns a future-prior predictor
that continues to condition the policy at deployment~\cite{bridgewa}.
FWC-WAM instead uses future changes to supervise the WAM's native
action-to-observation attention directly. It requires no separate teacher,
offline target cache, or learned future predictor, and removes the entire
supervisory path after training. Thus, our contribution is not another
World Action architecture, but a training interface that converts future
world prediction into current action-relevant perception.

\begin{figure*}[t]
    \centering
    \includegraphics[width=\textwidth]{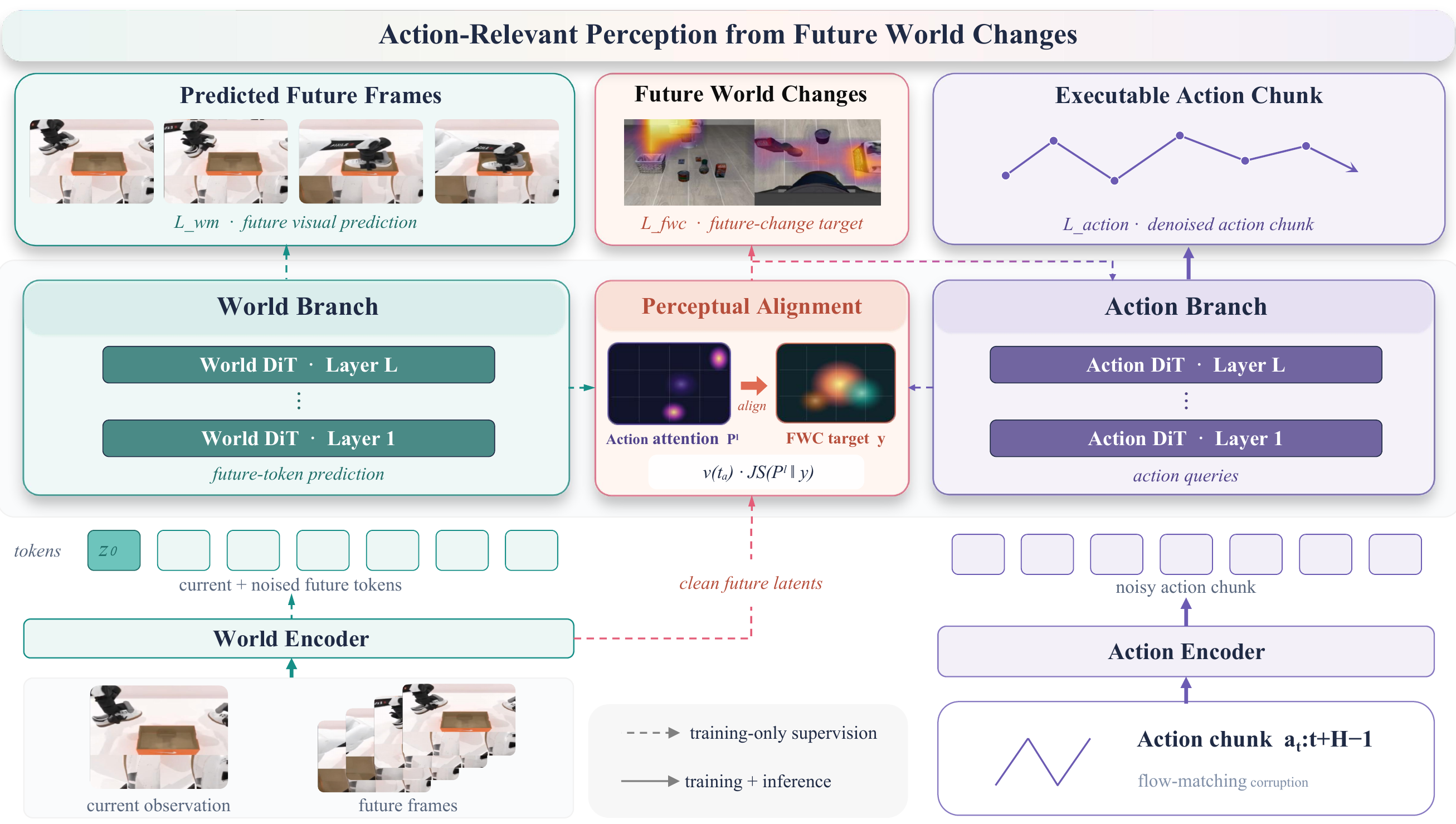}
    \caption{Overall framework of \textsc{FWC-WAM}. Demonstrated future
    frames are converted into a future-change target
    $\mathbf{y}$. \textsc{FPA}
    aligns the policy's native action-to-observation grounding with this target,
    while \textsc{UAD} suppresses high-attention sinks in regions
    weakly supported by the demonstrated transition. The auxiliary path is used
    only during training.}
    \label{fig:overview}
\end{figure*}

\section{Method}
\label{sec:method}

\subsection{Problem Setup and Overview}
\label{sec:method_overview}

We consider demonstrations
$\mathcal{D}=\{(\mathbf{o}_{0:T},\mathbf{a}_{0:H-1},\ell)\}$ containing a
multi-view visual trajectory, an action chunk, and a language instruction. A
World Action model predicts both future visual dynamics and actions. We denote
its two standard denoising or flow-matching objectives by
\begin{equation}
    \begin{aligned}
    \mathcal{L}_{\mathrm{WM}}
    &=
    \mathbb{E}\!\left[
        w_v(t_v)
        \left\|\hat{\mathbf{u}}^v_{t_v}-\mathbf{u}^v_{t_v}\right\|_2^2
    \right],\\
    \mathcal{L}_{\mathrm{action}}
    &=
    \mathbb{E}\!\left[
        w_a(t_a)
        \left\|\hat{\mathbf{u}}^a_{t_a}-\mathbf{u}^a_{t_a}\right\|_2^2
    \right],
    \end{aligned}
    \label{eq:base_objectives}
\end{equation}
where the video and action noise levels are sampled independently. Sharing a
multimodal backbone under these objectives does not require action prediction
to use the current visual regions that participate in the demonstrated
transition.

FWC-WAM adds a training-only perceptual objective. It (i) summarizes future
world changes as a soft target on the initial-observation token grid, (ii)
extracts the action branch's native grounding on that grid, and (iii) aligns
supported attention while suppressing strong unsupported responses. The
resulting loss is denoted $\mathcal{L}_{\mathrm{FWC}}$ in
Fig.~\ref{fig:overview}; all quantities used to construct it are detached from
the target side and removed at deployment.

\subsection{Future-Change Spatial Supervision}
\label{sec:future_change_target}

Let $\mathbf{z}_t\in\mathbb{R}^{D\times H_z\times W_z}$ be the clean native
video latent at time $t$. To capture both brief motion and persistent state
change, we compare each future latent with its preceding latent and with the
initial latent:
\begin{equation}
    \begin{aligned}
    d^{\mathrm{adj}}_t(p)
    &=
    \sqrt{D^{-1}\!
        \left\|\mathbf{z}_t(p)-\mathbf{z}_{t-1}(p)\right\|_2^2+\epsilon},\\
    d^{\mathrm{anc}}_t(p)
    &=
    \sqrt{D^{-1}\!
        \left\|\mathbf{z}_t(p)-\mathbf{z}_{0}(p)\right\|_2^2+\epsilon},\\
    E(p)
    &=
    \max_t\left[
        \alpha_{\mathrm{adj}}d^{\mathrm{adj}}_t(p)
        +\alpha_{\mathrm{anc}}d^{\mathrm{anc}}_t(p)
    \right].
    \end{aligned}
    \label{eq:future_change_field}
\end{equation}
Padded transitions are excluded. We pool $E$ to the first-frame token grid and
normalize it separately for each camera using robust quantiles. Within each
view, values below a change floor are clipped, the remaining scores are
normalized with a small uniform floor, and a soft camera weight is assigned
from that view's change energy. If $\pi_i^c$ is the resulting within-camera
distribution and $\omega_c$ its camera mass, the final target is
\begin{equation}
    y_i=\omega_c\pi_i^c,\qquad i\in\mathcal{I}_c,\qquad \sum_i y_i=1.
    \label{eq:future_change_target}
\end{equation}
This camera-aware normalization prevents one view from dominating solely due
to latent scale. The target $\mathbf{y}$ is stop-gradient; samples without a
valid transition or a non-degenerate change field are skipped by the auxiliary
loss.

\subsection{Action-to-Observation Grounding}
\label{sec:action_grounding}

We supervise attention already present in the action branch rather than adding
a grounding head. Let $A^{l,h}_{qi}$ be the native attention probability from
action query $q$ to initial-observation token $i$ at layer $l$ and head $h$.
We condition on the attention mass assigned to the initial observation,
average over heads and selected layers $\mathcal{S}$, and then aggregate valid
action queries:
\begin{equation}
    \begin{aligned}
    P^l_{qi}
    &=
    \frac{1}{N_h}\sum_h
    \frac{A^{l,h}_{qi}}
         {\sum_{j\in\mathcal{V}_0}A^{l,h}_{qj}+\epsilon},\\
    \bar{P}_{i}
    &=
    \frac{1}{Q}\sum_{q\in\mathcal{Q}}
    \frac{1}{|\mathcal{S}|}\sum_{l\in\mathcal{S}}P^l_{qi}.
    \end{aligned}
    \label{eq:action_grounding}
\end{equation}
Padded queries are ignored, and the action mask prevents access to future
visual tokens. When FlashAttention does not expose probabilities, we locally
recompute them from the same RoPE-transformed queries, keys, and mask. This
recomputation is used only for the auxiliary loss and does not replace the
policy's original attention output.

\subsection{Future-Change Perceptual Alignment}
\label{sec:fpa}

\textbf{Future-Change Perceptual Alignment (FPA)} transfers positive spatial
support from future world changes to current action perception:
\begin{equation}
    \mathcal{L}_{\mathrm{FPA}}
    =
    \lambda_{\mathrm{FPA}}\,
    \mathbb{E}_b\!\left[
        \nu(t_a)\,
        \operatorname{JS}\!\left(
            \bar{\mathbf{P}}_b\,\|\,\mathbf{y}_b
        \right)
    \right].
    \label{eq:fpa}
\end{equation}
Jensen--Shannon divergence~\cite{menendez1997jensen} is bounded and symmetric, making it stable when the
two distributions have different concentration. The monotonic weight
$\nu(t_a)$ emphasizes less corrupted action queries, whose attention is more
semantically meaningful.

\subsection{Unsupported Attention Debiasing}
\label{sec:uad}

Positive alignment can still leave a few sharp attention sinks in regions with
little future-change support. \textbf{Unsupported Attention Debiasing (UAD)}
therefore performs per-camera hard-negative mining. For each valid action
query, it restricts candidates to the lowest-support portion of $\mathbf{y}$,
selects the top-$K$ responses under $P_{qi}$, and penalizes their summed
attention mass:
\begin{equation}
    \mathcal{L}_{\mathrm{UAD}}
    =
    \lambda_{\mathrm{UAD}}\,
    \mathbb{E}_b\!\left[
        \nu(t_a)\,g_b\,
        \frac{1}{Q_b}
        \sum_{q,c}\sum_{i\in\mathcal{H}_{bqc}}P_{bqi}
    \right],
    \label{eq:uad}
\end{equation}
where $\mathcal{H}_{bqc}$ contains the mined hard negatives. Focusing on the
largest unsupported responses targets shortcut-like sinks more directly than
averaging over all background tokens.

\paragraph{Confidence-aware negative supervision.}
A diffuse change field can result from weak motion, noise, occlusion, or a
transition that is only partially visible. Such a field remains useful as a
soft FPA target, but it does not define reliable negatives. We therefore
compute a detached confidence score $g_b\in[0,1]$ from how concentrated the raw
future-change energy is relative to a uniform field. Per-camera concentration
scores are combined according to each view's change energy and mapped through
two fixed thresholds: concentrated transitions receive full UAD, ambiguous
ones receive a reduced penalty, and nearly uniform changes disable UAD. The
gate affects only negative supervision; FPA remains active for every valid
target.

\subsection{Training Objective and Deployment}
\label{sec:training_deployment}

The three losses shown in Fig.~\ref{fig:overview} are combined as
\begin{equation}
    \begin{aligned}
    \mathcal{L}_{\mathrm{FWC}}
    =
    \mathcal{L}_{\mathrm{FPA}}
    +
    \mathcal{L}_{\mathrm{UAD}},
    \qquad 
    \\
    \mathcal{L}
    =
    \lambda_{\mathrm{WM}}\mathcal{L}_{\mathrm{WM}}
    +
    \lambda_{\mathrm{action}}\mathcal{L}_{\mathrm{action}}
    +
    \lambda_{\mathrm{FWC}}\mathcal{L}_{\mathrm{FWC}},
    \end{aligned}
    \label{eq:total_objective}
\end{equation}
where $\lambda_{\mathrm{WM}}$, $\lambda_{\mathrm{action}}$, and
$\lambda_{\mathrm{FWC}}$ balance future prediction, action prediction, and
future-change perceptual supervision, respectively. We use equal adjacent and
anchor weights, supervise the final six transformer layers, define the
low-support set as the bottom 50\% of target tokens, and mine the strongest
5\% as hard negatives. Unless stated otherwise,
$\lambda_{\mathrm{FPA}}=0.5$ and $\lambda_{\mathrm{UAD}}=0.1$ within
$\mathcal{L}_{\mathrm{FWC}}$.

At deployment, future frames, change-field construction, explicit attention
recomputation, FPA, UAD, and confidence gating are disabled. The policy
therefore retains exactly the observations, parameters, attention
implementation, and action-sampling path of its underlying FastWAM model, with
no additional inference-time computation.

\providecommand{\method}{\textsc{FWC-WAM}}
\providecommand{\FPA}{\textsc{FPA}}
\providecommand{\UAD}{\textsc{UAD}}
\providecommand{\TBD}{\textcolor{red!70!black}{\textsc{tbd}}}

\section{Experiments}
\label{sec:experiments}

Our experiments follow the claims made above. \textbf{(Q1) Effectiveness:}
does future-change supervision improve both in-distribution manipulation and
robust generalization? \textbf{(Q2) Learning interface:} is training-only
perceptual supervision more effective than action-only denoising, joint
video--action denoising, or conditioning on a predicted future?
\textbf{(Q3) Mechanism:} how much do \FPA{}, \UAD{}, and
the supervised layer choice each contribute? \textbf{(Q4) Consequence:} do
the gains coincide with more action-relevant visual grounding while preserving
the backbone's deployment pathway and cost?

\subsection{Experimental Setup}
\label{sec:exp_setup}

\paragraph{Benchmarks.}
We evaluate on LIBERO~\cite{liu2023libero},
LIBERO-Plus~\cite{fei25libero-plus}, and
RoboTwin~2.0~\cite{chen2025robotwin}, together with a separate physical-robot
study. Standard LIBERO comprises four suites---\textsc{Spatial},
\textsc{Object}, \textsc{Goal}, and \textsc{Long} (LIBERO-10)---covering
spatial relations, object-centric skills, goal-conditioned manipulation, and
long-horizon tasks. LIBERO-Plus expands this task family into 10,030 zero-shot
instances across seven perturbation dimensions: camera viewpoint, robot
initial state, language instruction, lighting, background texture, sensor
noise, and object layout. RoboTwin~2.0 contains 50 diverse bimanual tasks and
supports both clean and randomized evaluation. Our real-world evaluation uses
two long-horizon tasks, \emph{Pour Water} and \emph{Clear the Table}. For detailed implementation information of the real-world experiment, please refer to the appendix.

\paragraph{Evaluation protocol.}
On standard LIBERO, we evaluate 50 initial states for each of the 40 tasks,
for 2,000 episodes in total. On LIBERO-Plus, we run one rollout for every
perturbed instance and wait 10 simulator steps after reset. We use horizons of 400
steps for \textsc{Spatial}, \textsc{Object}, and \textsc{Goal}, and 700 steps
for \textsc{Long}. On RoboTwin~2.0, all methods use the same mixture of clean
and randomized demonstrations and are evaluated in both settings; the final
score averages clean and randomized success over all 50 tasks. We evaluated FastWAM and FWC-WAM on an AgileX Split-Type ALOHA platform equipped with two PiPER arms. Both policies were trained on the same data and executed actions at 30 Hz using the same observation and inference settings. We ran 30 independent trials per method per task. In \emph{Pour Water}, success required pouring water from the jug into the cup without spilling onto the table and then returning the jug to the table. In \emph{Clear the Table}, success required placing all tabletop trash in the bin.

\paragraph{Architecture and training.}
We build \method{} on FastWAM~\cite{yuan2026fastwam}, using a
Wan2.2-TI2V-5B world branch and a 30-layer action branch. LIBERO uses two RGB
views resized to $224\times224$ and concatenated horizontally, while RoboTwin
uses a three-view $384\times320$ mosaic. Models are optimized in bfloat16 with
a learning rate of $10^{-4}$; the main LIBERO model is trained for 20,000
updates. We supervise action-to-initial-observation attention in layers
24--29 with $\lambda_{\mathrm{FPA}}=0.5$ and
$\lambda_{\mathrm{UAD}}=0.1$. 

\paragraph{Baselines.}
We compare against representative VLA policies and World Action models,
including OpenVLA~\cite{openvla}, WorldVLA~\cite{worldvla},
UniVLA~\cite{univla}, $\pi_0$~\cite{pi0},
OpenVLA-OFT~\cite{openvla-oft}, RIPT-VLA~\cite{ript-vla},
FastWAM~\cite{yuan2026fastwam}, and Bridge-WA~\cite{bridgewa}.
LIBERO-Plus results for published methods are taken from the benchmark
comparison. All controlled variants use the same backbone, training data, observations, and action decoder. In
particular, we compare four World Action learning paradigms: FastWAM-style
action denoising from the current observation, joint video-action denoising,
an inverse-dynamics-coupled model (IDM-WAM) that conditions action prediction
on a generated future, and our training-only future-change supervision. The
RoboTwin comparison includes reported methods trained on the same
clean-plus-randomized data protocol.

\subsection{Main Results}
\label{sec:main_results}

\begin{table*}[!t]
  \centering
  \caption{Success rate (\%) on standard LIBERO and zero-shot
  LIBERO-Plus. Baseline success rates are taken from the cited studies. Best results are \textbf{bold}.}
  \label{tab:libero_main}
  \scriptsize
  \setlength{\tabcolsep}{3.0pt}
  \begin{tabular}{lrrrrrrrrrrrrr}
    \toprule
    & \multicolumn{5}{c}{LIBERO} & \multicolumn{8}{c}{LIBERO-Plus} \\
    \cmidrule(lr){2-6}\cmidrule(lr){7-14}
    Method & Spatial & Object & Goal & Long & Overall
      & Camera & Robot & Language & Light & Background & Noise & Layout & Avg. \\
    \midrule
    OpenVLA~\cite{openvla}
      & 84.7 &88.4 & 79.2 & 53.7 & 76.5
      & 0.8 & 3.5 & 23.0 & 8.1 & 34.8 & 15.2 & 28.5 & 15.6 \\
    WorldVLA~\cite{worldvla}
      & 85.6 & 89.0 & 82.6 & 59.0 & 79.1
      & 0.1 & 27.9 & 41.6 & 43.7 & 17.1 & 10.9 & 38.0 & 25.0 \\
    NORA~\cite{hung2025nora}
      & 92.2 & 95.4 & 89.4 & 74.6 & 87.9
      & 2.2 & 37.0 & 65.1 & 45.7 & 58.6 & 12.8 & 62.1 & 39.0 \\
    UniVLA~\cite{univla}
      & 96.5 & 96.8 & 95.6 & 92.0 & 95.2
      & 1.8 & 46.2 & 69.6 & 69.0 & 81.0 & 21.2 & 31.9 & 42.9 \\
    $\pi_0$~\cite{pi0}
      & 96.8 & 98.8 & 95.8 & 85.2 & 94.1
      & 13.8 & 6.0 & 58.8 & 85.0 & 81.4 & 79.0 & 68.9 & 53.6 \\
    $\pi_0$-FAST~\cite{pertsch2025pi0fast}
      & 96.4 & 96.8 & 88.6 & 60.2 & 85.5
      & 65.1 & 21.6 & 61.0 & 73.2 & 73.2 & 74.4 & 68.8 & 61.6 \\
    RIPT-VLA~\cite{ript-vla}
      & 98.6 & 98.6 & \textbf{99.0} & 93.8 & 97.5
      & 55.2 & 31.2 & 77.6 & 88.4 & 91.6 & 73.5 & 74.2 & 68.4 \\
    OpenVLA-OFT~\cite{openvla-oft}
      & 97.6 & 98.4 & 97.9 & 94.5 & 97.1
      & 56.4 & 31.9 & 79.5 & 88.7 & 93.3 & 75.8 & 74.2 & 69.6 \\
    JEPA-VLA~\cite{miao2026jepa-vla}
      & 97.2 &98.0 & 95.6 & 94.8 & 96.4
      & 0.4 & 25.7 & 54.4 & 38.0 & 23.9 & 4.1 & 32.8 & 25.6 \\
    Bridge-WA~\cite{bridgewa}
      & -- & -- & -- & -- & --
      & 25.0 & \textbf{92.8} & 77.2 & \textbf{96.7} & \textbf{94.3}
      & 64.8 & 69.3 & 72.1 \\
    HoloBrain-0-QW~\cite{lin2026holobrain}
      & 97.2 & 99.6 & 97.6 & 95.2 & 97.4
      & 66.3 & 49.0 & 65.9 & 94.9 & 93.3
      & 73.1 & 78.2 & 72.6 \\
    HiMem-WAM~\cite{sun2026himem}
      & 98.2 & 99.8 & 98.4 & 94.5 & 97.7
      & \textbf{78.2} & 38.1 & 76.6 & 92.2 & 91.0
      & 80.7 & 74.9 & 76.0 \\
    \midrule
    FastWAM~\cite{yuan2026fastwam}
      & 98.2 & \textbf{100.0} & 97.0 & 95.2 & 97.6
      & 16.4 & 44.5 & 68.9 & 78.2 & 53.7 & 37.7 & 60.7 & 51.5 \\
    \method{} (ours)
      & \textbf{99.2} & 99.8 & 98.2 & \textbf{97.0} & \textbf{98.6}
      & 51.9 & 80.4 & \textbf{88.6} & 94.7 & 74.2
      & \textbf{81.1} & \textbf{82.7} & \textbf{79.1} \\
    \bottomrule
  \end{tabular}
\end{table*}

\paragraph{Simulation results: LIBERO and LIBERO-Plus.}
Table~\ref{tab:libero_main} reports both standard and shifted evaluation. On
standard LIBERO, \method{} achieves 98.6\% success, improving its FastWAM
backbone by 1.0 point and OpenVLA-OFT by 1.5 points. Although the gain is
compressed by benchmark saturation, \method{} improves three suites and remains
within 0.2 points of the saturated FastWAM result on LIBERO-Object. The difference becomes substantially larger on LIBERO-Plus:
\method{} obtains 79.1\%, a 27.6-point improvement over FastWAM and a 3.1-point
improvement over HiMem-WAM. Relative to
FastWAM, it improves all seven perturbation dimensions, with particularly
large gains under camera shifts ($+35.5$), robot initial-state changes
($+35.9$), and sensor noise ($+43.4$). It also gives the best reported
language, noise, layout, and average performance. Together, the standard and
shifted evaluations indicate that future-change supervision primarily changes
which visual evidence the action branch uses, rather than merely increasing
its capacity to fit the training distribution.

The remaining failures are structured. Camera viewpoint remains the hardest
dimension at 51.9\%, and success decreases from 92.5\% at perturbation level 1
to 50.7\% at level 5. Under background perturbations, FWC-WAM trails Bridge-WA (74.2\% vs. 94.3\% success). These results expose a limitation of the current
approach: future-change supervision can improve evidence selection within the
observed support, but does not by itself guarantee invariance to severe
viewpoint changes.

\paragraph{RoboTwin~2.0.}
Table~\ref{tab:robotwin_main} evaluates transfer beyond single-arm LIBERO to
50 bimanual manipulation tasks. \method{} reaches 93.0\% in the clean setting
and 92.6\% under randomization, yielding a 92.8\% average. FWC-WAM exceeds FastWAM and LingBot-VA in average success rate by 0.9 and 0.5 percentage points, respectively. The small 0.4-point clean-to-randomized drop further shows that the gain
persists under appearance and state variation and is not tied to the LIBERO
observation format.

\begin{table}[!t]
  \centering
  \caption{Evaluation on RoboTwin~2.0. Results are averaged across all 50
  tasks under clean and randomized evaluation settings; all methods use
  clean-plus-randomized training data for a consistent comparison. Best
  results are \textbf{bold}.}
  \label{tab:robotwin_main}
  \scriptsize
  \setlength{\tabcolsep}{4pt}
  \begin{tabular}{lccc}
    \toprule
    Model & Clean & Random & Avg. \\
    \midrule
    \multicolumn{4}{c}{\textit{Vision--Language--Action Models}} \\
    \midrule
    $\pi_0$~\cite{pi0} & 65.9 & 58.4 & 62.2 \\
    X-VLA~\cite{zheng2025x-vla} & 72.9 & 72.8 & 72.9 \\
    $\pi_{0.5}$~\cite{black2025pi05} & 82.7 & 76.8 & 79.8 \\
    Abot-M0~\cite{yang2026abot} & 81.2 & 80.4 & 80.8 \\
    LingBot-VLA~\cite{lingbot-vla} & 86.5 & 85.3 & 85.9 \\
    HoloBrain-0-QW~\cite{lin2026holobrain} & 91.9 & 92.3 & 92.1 \\
    \midrule
    \multicolumn{4}{c}{\textit{World Action Models}} \\
    \midrule
    Motus~\cite{motus} & 88.7 & 87.0 & 87.9 \\
    GigaWorld-Policy~\cite{ye2026gigaworld} & 85.6 & 85.3 & 85.5 \\
    LingBot-VA~\cite{lingbot-va} & 92.9 & 91.6 & 92.3 \\
    \midrule
    Fast-WAM~\cite{yuan2026fastwam} & 91.9 & 91.8 & 91.9 \\
    \method{} (ours) & \textbf{93.0} & \textbf{92.6} & \textbf{92.8} \\
    \bottomrule
  \end{tabular}
\end{table}

\paragraph{Real-world evaluation: Pour Water and Clear the Table.}
We finally test whether the same training signal transfers to physical
manipulation without changing the deployed policy. \emph{Pour Water} requires
stable grasping, container alignment, and contact-aware execution, whereas
\emph{Clear the Table} requires repeated localization and transport as the
scene evolves. Under the matched protocol in Table~\ref{tab:real_robot},
\method{} improves success from 40.0\% to 70.0\% on \emph{Pour Water} and
from 30.0\% to 50.0\% on \emph{Clear the Table}, increasing average success
from 35.0\% to 60.0\%. This $+25.0$-point gain provides complementary evidence
that the learned perceptual bias transfers beyond simulation.

\begin{table}[!t]
  \centering
  \caption{Real-world task success rate (\%). All methods use the same
  demonstrations and are evaluated under the same trial protocol per task.
  Best results are \textbf{bold}.}
  \label{tab:real_robot}
  \scriptsize
  \setlength{\tabcolsep}{2.5pt}
  \begin{tabular}{lccc}
    \toprule
    Method & \shortstack{Pour\\Water} & \shortstack{Clear the\\Table}
      & Avg. \\
    \midrule
    Fast-WAM & 40.0\% & 30.0\% & 35.0\% \\
    \method{} (ours) & \textbf{70.0\%} & \textbf{50.0\%} & \textbf{60.0\%} \\
    \bottomrule
  \end{tabular}
\end{table}

\subsection{Ablation Studies}
\label{sec:ablations}

All ablations are evaluated on LIBERO-Plus with the
same observation, action, and evaluation protocol as the main model.

\paragraph{Comparison of World Action learning paradigms.}
Table~\ref{tab:paradigm_ablation} controls the backbone and data while changing
only how future prediction interacts with action learning. FastWAM-style
denoising has no explicit cross-objective transfer; joint denoising predicts
video and action tokens as peer streams; IDM-WAM conditions action inference
on a generated future; and \method{} uses demonstrated future changes only
during training. This comparison tests whether the benefit comes merely from
stronger structural coupling or specifically from using future changes to
supervise current perception.

\begin{table}[!t]
  \centering
  \caption{Comparison of World Action learning paradigms on LIBERO-Plus
  (success rate, \%) across the seven perturbation dimensions.}
  \label{tab:paradigm_ablation}
  \scriptsize
  \setlength{\tabcolsep}{1.3pt}
  \begin{tabular}{lrrrrrrrr}
    \toprule
    Paradigm & Cam. & Robot & Lang. & Light & Backgr. & Noise & Layout & Avg. \\
    \midrule
    FastWAM-style & 16.4 & 44.5 & 68.9 & 78.2 & 53.7 & 37.7 & 60.7 & 51.5 \\
    Joint denoising & 49.1 & 76.3 & \textbf{92.3} & \textbf{95.0}
      & 58.3 & 66.8 & 80.6 & 74.0 \\
    IDM-WAM & 49.3 & 80.3 & 92.2 & 91.3 & 55.8 & 71.6 & 80.7 & 74.5 \\
    \method{} (ours) & \textbf{51.9} & \textbf{80.4} & 88.6 & 94.7
      & \textbf{74.2} & \textbf{81.1} & \textbf{82.7}
      & \textbf{79.1} \\
    \bottomrule
  \end{tabular}
\end{table}

\method{} achieves 79.1\%, compared with 74.0\% for joint denoising and
74.5\% for IDM-WAM, while retaining the FastWAM inference pathway. Its
advantage is concentrated in the visually brittle dimensions: compared with
joint denoising, it gains 15.9 points on background and 14.3 points on sensor
noise; compared with IDM-WAM, the corresponding gains are 18.4 and 9.5 points.
Joint denoising and IDM-WAM remain slightly stronger on language, and joint
denoising is marginally better under lighting. Thus, the average improvement
does not arise uniformly from extra future--action connectivity. It is most
pronounced where the policy must reject spurious visual cues, supporting our
choice to use future changes as perceptual supervision rather than as an
additional inference-time input.

\paragraph{Component ablation.}
Table~\ref{tab:component_ablation} progressively adds the two proposed
components to the FastWAM-style backbone. \FPA{} raises average success from
51.5\% to 77.3\%, a 25.8-point gain, establishing future-change alignment as
the primary source of improvement. Adding gated \UAD{} further increases the
average to 79.1\%. Although smaller in aggregate, this gain is systematic in
six of seven dimensions and is largest for layout ($+4.3$), background
($+3.2$), language ($+2.3$), camera ($+2.0$), and robot-state ($+2.0$)
variation; lighting decreases by 1.7 points. We therefore interpret \UAD{} as
a targeted refinement that removes unsupported high-attention shortcuts,
while confidence gating prevents ambiguous future changes from supplying
unreliable negatives.

\begin{table}[!t]
  \centering
  \caption{Component ablation on LIBERO-Plus (success rate, \%). The two components are added progressively to the
  same FastWAM-style backbone. }
  \label{tab:component_ablation}
  \scriptsize
  \setlength{\tabcolsep}{1.3pt}
  \begin{tabular}{lrrrrrrrr}
    \toprule
    Components & Cam. & Robot & Lang. & Light & Backgr. & Noise & Layout & Avg. \\
    \midrule
    Baseline & 16.4 & 44.5 & 68.9 & 78.2 & 53.7 & 37.7 & 60.7 & 51.5 \\
    \FPA{} & 49.9 & 78.4 & 86.3 & \textbf{96.4} & 71.0 & 80.5 & 78.4 & 77.3 \\
    \FPA{}+\UAD{} & \textbf{51.9} & \textbf{80.4} & \textbf{88.6}
      & 94.7 & \textbf{74.2} & \textbf{81.1} & \textbf{82.7}
      & \textbf{79.1} \\
    \bottomrule
  \end{tabular}
\end{table}

\paragraph{Which layers contain action-relevant spatial semantics?}
Table~\ref{tab:layer_ablation} applies the same \FPA{}+\UAD{} objective to
non-overlapping groups of six Transformer layers. Average performance rises
monotonically from 58.3\% in layers 0--5 to 79.1\% in layers 24--29. Applying
the objective to all 30 layers reaches only 72.4\%, 6.7 points below the final
six layers. The result suggests that early layers are still constructing local
appearance features, whereas late action layers expose the task-conditioned
visual readout used by the action head. Supervising every layer therefore
over-constrains useful intermediate computation; targeting layers 24--29
places the signal closest to the control decision.

\begin{table}[!t]
  \centering
  \caption{Layer placement for \FPA{}+\UAD{} on LIBERO-Plus (success rate,
  \%) across the seven perturbation dimensions.}
  \label{tab:layer_ablation}
  \scriptsize
  \setlength{\tabcolsep}{1.3pt}
  \begin{tabular}{lrrrrrrrr}
    \toprule
    Layers & Cam. & Robot & Lang. & Light & Backgr. & Noise & Layout & Avg. \\
    \midrule
    0--5 & 27.1 & 64.9 & 77.6 & 84.6 & 41.0 & 48.2 & 64.7 & 58.3 \\
    6--11 & 30.9 & 69.9 & 74.9 & 87.7 & 45.8 & 57.5 & 66.9 & 61.9 \\
    12--17 & 37.1 & 71.6 & 80.1 & 88.6 & 51.6 & 68.6 & 68.7 & 66.6 \\
    18--23 & 40.0 & 74.4 & 82.7 & 93.6 & 61.2 & 75.5 & 74.3 & 71.7 \\
    24--29 & \textbf{51.9} & 80.4 & \textbf{88.6}
      & \textbf{94.7} & \textbf{74.2} & \textbf{81.1} & \textbf{82.7}
      & \textbf{79.1} \\
    0--29 & 31.5 & \textbf{82.1} & 86.1 & 93.2 & 64.4 & 73.9
      & 75.7 & 72.4 \\
    \bottomrule
  \end{tabular}
\end{table}

\paragraph{Ground-truth versus predicted future change.}
The default target is constructed from demonstrated future world changes. We
replace it with the video branch's predicted future while keeping the
architecture, objective, and deployment path fixed. Predicted changes still
reach 74.9\%, 23.4 points above the FastWAM-style baseline, demonstrating that
the world branch can provide useful self-supervision. Demonstrated changes
reach 79.1\%, a further 4.2-point improvement, showing that the quality of the
perceptual target matters: prediction errors and omissions in the generated
future weaken the learning signal. Neither variant requires a future rollout
at deployment.

\begin{table}[!t]
  \centering
  \caption{Source of future-change supervision on LIBERO-Plus (success rate,
  \%) .}
  \label{tab:future_source_ablation}
  \scriptsize
  \setlength{\tabcolsep}{1.3pt}
  \begin{tabular}{lrrrrrrrr}
    \toprule
    Future source & Cam. & Robot & Lang. & Light & Backgr. & Noise & Layout & Avg. \\
    \midrule
    Demonstrated future & \textbf{51.9} & \textbf{80.4} & \textbf{88.6}
      & \textbf{94.7} & \textbf{74.2} & \textbf{81.1}
      & \textbf{82.7} & \textbf{79.1} \\
    Predicted future & 50.3 & 74.8 & 85.3 & 90.6 & 69.7 & 76.3 & 77.6 & 74.9 \\
    \bottomrule
  \end{tabular}
\end{table}

\subsection{Grounding Analysis}
\label{sec:grounding_analysis}

\begin{figure}[t]
  \centering
  \includegraphics[width=0.5\textwidth]{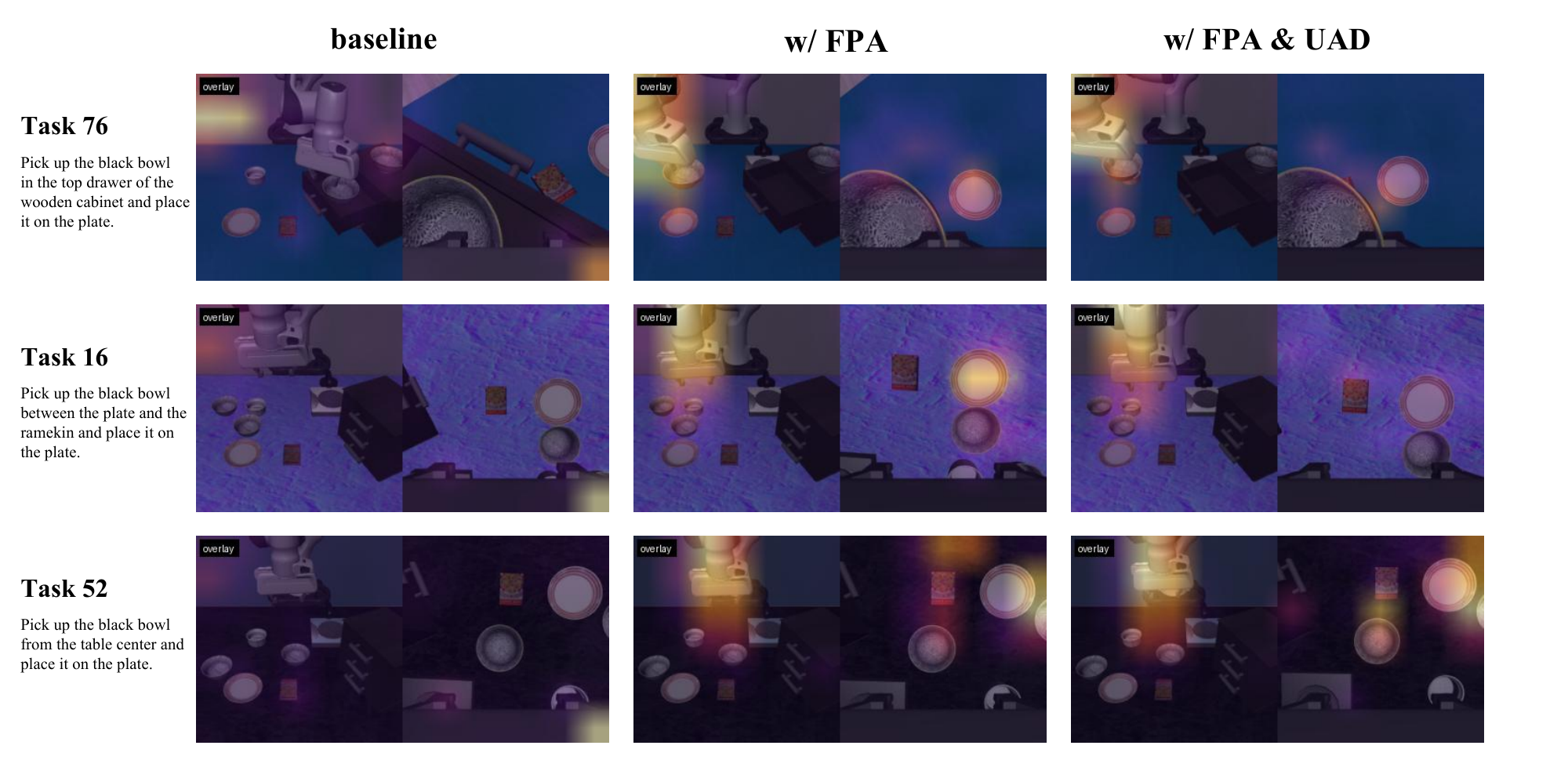}
  \caption{Qualitative comparison of late-layer action-to-observation attention
  on three representative LIBERO tasks. Each row shows the same task under the
  FastWAM baseline, \FPA{}, and \FPA{}+\UAD{}.}
  \label{fig:attention_comparison}
\end{figure}

We qualitatively inspect the native action-to-initial-observation attention
under the same tasks, replanning steps, and layer aggregation for FastWAM,
\FPA{}, and \FPA{}+\UAD{}. As shown in
Fig.~\ref{fig:attention_comparison}, the baseline often concentrates on static
image boundaries, background regions, or an isolated salient object unrelated
to the current manipulation. \FPA{} redirects the readout toward regions
supported by the demonstrated future change, including manipulated objects and
robot--object neighborhoods. Adding \UAD{} further suppresses isolated peaks
outside that support, producing a more compact task-relevant readout. Attention
is only a diagnostic and not, by itself, causal evidence; the controlled
component ablation in Table~\ref{tab:component_ablation} provides the
corresponding behavioral evidence.

\subsection{Efficiency and Deployment Cost}
\label{sec:efficiency}

Future frames are used only to construct the training target. At deployment,
\method{} removes target construction, attention recomputation, and confidence
gating, and retains exactly the FastWAM parameters, denoising schedule, and
action-inference graph. Consequently, its deployment parameter count and FLOPs
are unchanged by construction. We additionally measure action-generation
throughput on the same hardware after excluding one-time T5 instruction
encoding and observation VAE encoding, thereby isolating the policy computation
that differs across World Action paradigms. As summarized in
Fig.~\ref{fig:motivation}, both FastWAM and \method{} run at approximately 2.0 FPS,
whereas joint denoising and IDM-WAM run at approximately 1.2 and 1.0 FPS,
respectively. Thus, \method{} improves LIBERO-Plus success from 51.5\% to
79.1\% without reducing action-generation speed, while inference-time coupling
to future prediction incurs a clear latency cost. During training, the extra
work is limited to target construction and attention statistics in six of the
30 action layers.

\section{Conclusion}
\label{sec:conclusion}

We presented \method{}, a World Action model that uses demonstrated future
world changes as training-only supervision for current action perception.
Rather than conditioning control on an uncertain generated future, \FPA{}
aligns the policy's native action-to-observation attention with regions that
participate in subsequent world evolution, while \UAD{} suppresses strong
attention sinks that are weakly supported by those changes. A confidence gate
adapts this supervision to the reliability of the future-change signal. All
auxiliary computation is removed after training, so \method{} preserves the
inputs, action-generation pathway, and deployment cost of its FastWAM
backbone. Across standard LIBERO, LIBERO-Plus, and RoboTwin~2.0, \method{}
achieves average success rates of 98.6\%, 79.1\%, and 92.8\%, respectively.
The perturbation-level results and controlled ablations support the central
conclusion that future prediction is most useful for control when it teaches
the policy what to perceive, rather than serving as an additional input at
deployment.

\bibliography{aaai2027}


\end{document}